\documentclass[conference]{IEEEtran}
\IEEEoverridecommandlockouts

\usepackage{graphics} 
\usepackage{cite}
\usepackage{amsmath,amssymb,amsfonts}
\usepackage{algorithmic}
\usepackage{graphicx}
\usepackage{textcomp}
\usepackage{xcolor}
\usepackage[caption=false,font=footnotesize]{subfig}
\usepackage{calc}
\usepackage{multirow}
\usepackage{hyperref}

\def\BibTeX{{\rm B\kern-.05em{\sc i\kern-.025em b}\kern-.08em
    T\kern-.1667em\lower.7ex\hbox{E}\kern-.125emX}}

\begin{document}

\title{Buoyancy-Assisted Phase-Change Actuation of a Soft Robotic Limb Using Ambient Thermal Stimuli\\
}

\author{\IEEEauthorblockN{1\textsuperscript{st} Kawinna Nipatphonsakun}
\IEEEauthorblockA{\textit{Institute of Science and Engineering} \\
\textit{Kanazawa University}\\
Kanazawa, Japan \\
kawinna-nipat@se.kanazawa-u.ac.jp}
\and
\IEEEauthorblockN{2\textsuperscript{nd} Tetsuyou Watanabe}
\IEEEauthorblockA{\textit{Institute of Science and Engineering} \\
\textit{Kanazawa University}\\
Kanazawa, Japan \\
twata@se.kanazawa-u.ac.jp}
\thanks{
\copyright~2026 IEEE. Personal use of this material is permitted.
Permission from IEEE must be obtained for all other uses, in any
current or future media, including reprinting/republishing this
material for advertising or promotional purposes, creating new
collective works, for resale or redistribution to servers or lists,
or reuse of any copyrighted component of this work in other works.
DOI: 10.1109/AIM65483.2026.11658089.}
}


\maketitle

\begin{abstract}

Phase-change actuators provide a compact approach for untethered soft robotics by converting thermal energy into volumetric expansion of a working fluid. This study investigates a phase-change pouch actuator operating in a hybrid air-water environment, where thermal excitation and buoyancy jointly influence motion. A pouch filled with HFE-71DE was integrated into a lightweight exoskeletal limb that produces rotational bending at a hinge. Temperature response under different heating methods was examined, followed by evaluation of actuator geometries, energy consumption for vapor expansion, limb actuation, and submerged conditions. Experimental results show that the thick pouch actuator generated a larger volumetric expansion of 8.5 mm, compared with 5.8 mm for the flat design, while the flat actuator exhibited slightly higher actuation efficiency of 1.91 °/kJ compared with 1.88 °/kJ. Submerged experiments reveal that cold water suppresses phase change by acting as a thermal sink, whereas warm water provides convective heating and buoyancy assistance, enabling complete limb bending with an efficiency of 1.84 °/kJ. These results demonstrate the potential of environmentally assisted actuation for amphibious soft robotics.

\end{abstract}


\section{Introduction}

Soft robotics has emerged as a transformative field focused on compliant, deformable systems capable of interacting safely with humans and unstructured environments \cite{Rus,Ma}. Unlike traditional rigid robots, soft robots achieve motion and manipulation through material-level deformation, enabling applications in wearable technologies, biomedical devices, and biomimetic robotic systems \cite{Van,Yang,Yoon,Jiang,Xu}. The intrinsic compliance of soft structures allows adaptive interaction with complex surroundings, making them particularly suitable for tasks where safety and adaptability are required.
 
Among various actuation strategies, phase-change actuation provides an attractive strategy for converting thermal energy into mechanical motion. In these systems, a working fluid undergoes a liquid-vapor transition when heated, producing volumetric expansion that can drive bending, extension, or contraction \cite{Nishikawa,Li,Fonseca}. When integrated into sealed pouch structures, phase-change actuators can operate as compact, self-contained devices without requiring bulky pneumatic components \cite{Han,Hao,Gockowski,Decroly}. Similar pressure-driven motion is widely observed in biological systems, such as the hydraulic extension of spider legs and the buoyancy regulation of fish swim bladders, where internal pressure changes generate mechanical motion within sealed chambers. Pouch-based actuators offer a simple and scalable platform for implementing phase-change actuation. By heat-sealing thin membranes to enclose a working fluid, pouch motors can generate directional deformation with minimal structural complexity \cite{Niiyama,Yilmaz,Nguyen,Oh}. The integration of phase-change materials into such pouch structures enables fully sealed actuators that respond to thermal or electromagnetic stimuli, eliminating the need for tethered connections.

Although phase-change pouch actuators have been widely studied in air, their performance in submersible or buoyancy-assisted environments remains less explored. Previous studies have demonstrated underwater hovering systems \cite{Han2}, robotic swim bladders \cite{Kang}, and buoyancy-mediated structures \cite{Byun}. However, hybrid configurations in which the actuator operates across air-water interaction have received limited attention.

In this work, we investigate a phase-change pouch actuator operating in a hybrid air-water environment where the actuator is partially submerged while remaining exposed to radiative heating. The actuator is fabricated from a heat-sealed pouch filled with HFE-71DE and activated by using a thermal excitation. Two actuator geometries are examined to evaluate the influence of internal volume on expansion behavior, thermal response, and actuation dynamics. The actuator is integrated into a lightweight single-limb exoskeletal robot, where partial submersion introduces buoyancy that assists motion. The results demonstrate that buoyancy and environmental heat transfer can enhance motion efficiency and reduce mechanical resistance. This study establishes a foundation for environmentally stimulated amphibious soft robots, rehabilitation and assistive devices, and floating systems that utilize environmental heat and buoyancy for energy-efficient actuation with reduced onboard power requirements.

\section{Actuator Design and Working Principle}

\subsection{Phase-Change Pouch Actuator}

\begin{figure}[thpb]
   \centering
   \includegraphics[scale=1]{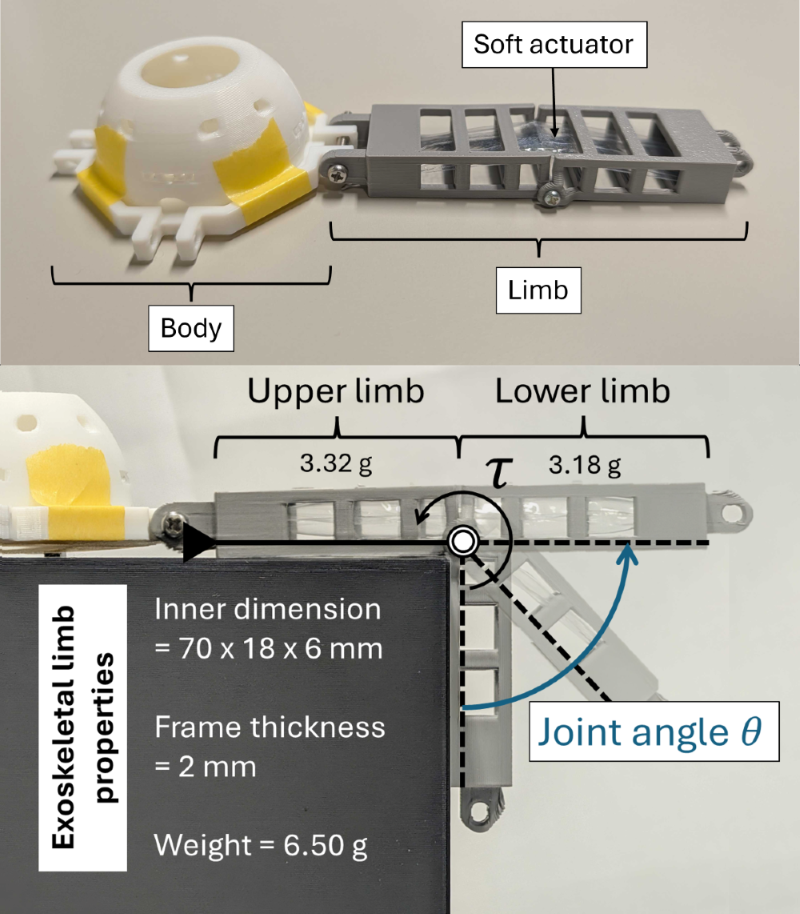}
   \caption{Prototype of the single-limb robot with a phase-change soft actuator embedded in a 3D-printed exoskeletal limb. Actuator expansion at the hinge generates rotational motion defined by the joint angle.}
   \label{Robot}
\end{figure}

The actuator consists of a sealed polyethylene pouch containing a small volume of phase-change fluid. The pouch is fabricated by heat-sealing the edges of a polyethylene film while leaving a small opening for fluid injection. After filling the pouch with the working fluid (KANEKO CHEMICAL, HFE-71DE), the opening is sealed by heat pressing to create a closed chamber. HFE-71DE was selected as the working fluid due to its low boiling point (approximately 41 °C) and chemical stability. When the pouch is heated, the liquid partially vaporizes, increasing the internal vapor pressure and causing the pouch to expand.

As shown in Fig. \ref{Robot}, the actuator is mechanically integrated into a 3D-printed exoskeletal limb near the hinge region. Expansion of the pouch generates a force that produces rotational bending at the joint, analogous to muscle contraction in biological limbs.

\subsection{Actuation Principle}

\begin{figure}[thpb]
   \centering
   \includegraphics[scale=1]{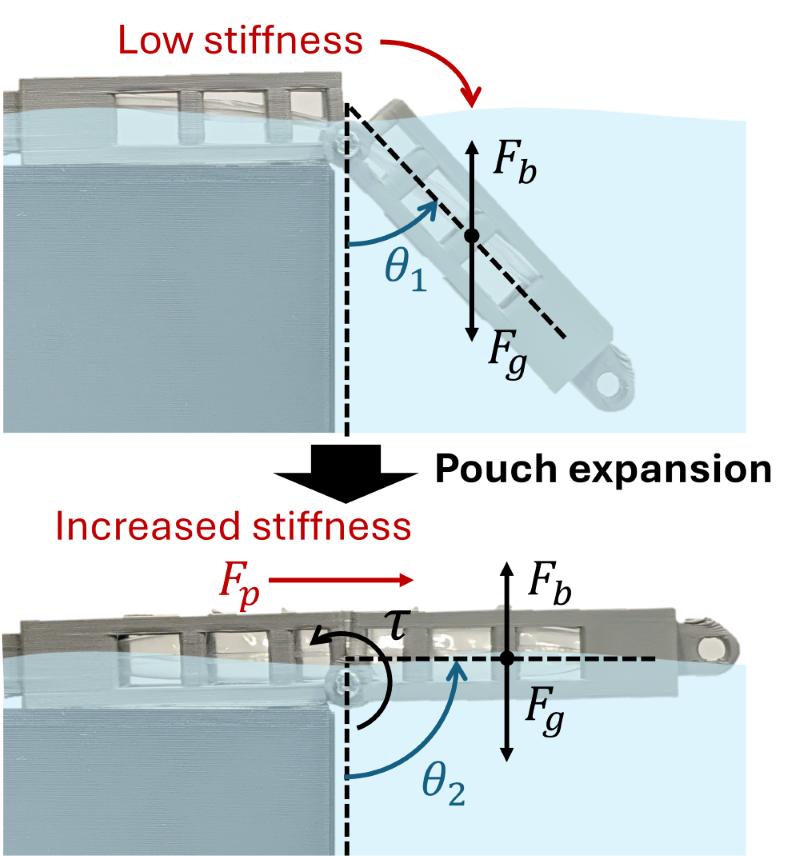}
   \caption{Actuation mechanism of the limb in water. Initially, the low-stiffness limb rotates downward under gravity $F_g$ and buoyancy $F_b$. When the phase-change actuator expands, the pressure force $F_p$ increases the stiffness. All forces combined generate torque $\tau$.}
   \label{Fabricated}
\end{figure}

The proposed limb actuator utilizes thermal phase change to convert environmental heat into mechanical motion. Heating the working fluid increases the vapor pressure inside the sealed pouch, generating an expansion force that actuates the limb, as shown in Fig.~\ref{Fabricated}.

Prior to phase change, the pressure-temperature relation of the vapor can be approximated by the ideal gas law. As the temperature increases, the internal pressure rises accordingly. When the fluid reaches its boiling region, vapor generation becomes the dominant mechanism, and the pressure inside the pouch is governed primarily by the saturation pressure of the working fluid. The pressure difference between the pouch interior and the surrounding environment produces an expansion force over the effective pouch area as,

$$F_p={\Delta P}A$$

where $\Delta P = {P_{internal}}-{P_{ambient}}$ and $A$ is the pouch actuator cross-sectional area. This force is transmitted to the limb and produces a joint torque

$$\tau_p =F_pr={\Delta P}Ar$$

where $r$ is the moment arm between the actuator force and the joint axis. The thermal energy supplied to the working fluid can be expressed as

$$Q = m_fc\Delta T + m_fLx$$

where $m_f$ is the fluid mass, $c$ is the specific heat, $L$ is the latent heat of vaporization, and $x$ represents the vaporized fraction of the fluid. This thermal energy drives the pressure increase that ultimately produces actuator torque and limb motion.

\subsection{Limb Mechanism and Buoyancy Interaction}

In submerged conditions, buoyancy further contributes to the effective torque acting on the limb. The buoyant force is given by

$${F_b = \rho g V_d}$$

where 
$\rho$ is the fluid density, $g$ is gravitational acceleration, and $V_d$ is the displaced volume. This force produces a buoyancy torque $\tau_b$ about the joint.
The net torque acting on the limb can therefore be expressed as

$${\tau = \tau_p + \tau_b - \tau_g}$$

where $\tau_g$ represents the gravitational torque of the limb. In submerged conditions, buoyancy reduces the effective gravitational load, thereby assisting actuator-driven rotation.

During actuation, the limb rotates from an initial angle $\theta_1$ to $\theta_2$ and ${\Delta \theta} = {\theta_2 - \theta_1}$, producing mechanical work that can be approximated as

$$W \approx \tau {\Delta \theta} $$

\section{Experimental Design}

\subsection{Radiative Thermal Excitation}

Experiments were conducted in a plastic box container (540 × 450 × 310 mm) with an open lid (Fig.~\ref{Setup}). Three acrylic plates were placed on three sides of the enclosure, including the top, to help retain heat within the chamber, although quantitative heat leakage was not evaluated in this study. The exoskeletal limb robot was mounted on a stand inside the enclosure. The joint angle $\theta$ was defined as the angle between the upper and lower limb segments. 

A reptile basking lamp (MARUKAN, RPS-26) positioned approximately 10 cm above the actuator served as the primary heating source, providing localized radiative heating. A halogen illumination source (SCHOTT, MegaLight 100) was also tested as an alternative heating method to provide localized thermal excitation during the experiments.

Actuation cycles were recorded using a digital camera operating at 60 fps, placed perpendicular to the limb motion. Two visual markers positioned at the hinge and limb tip allowed the joint angle to be calculated frame by frame. A thermal camera (FLIR One Pro) simultaneously recorded the temperature distribution of the actuator during heating.

\subsection{Actuator Geometry Conditions}

\begin{figure}[thpb]
   \centering
   \subfloat[]{
      \includegraphics[width=0.25\textwidth]{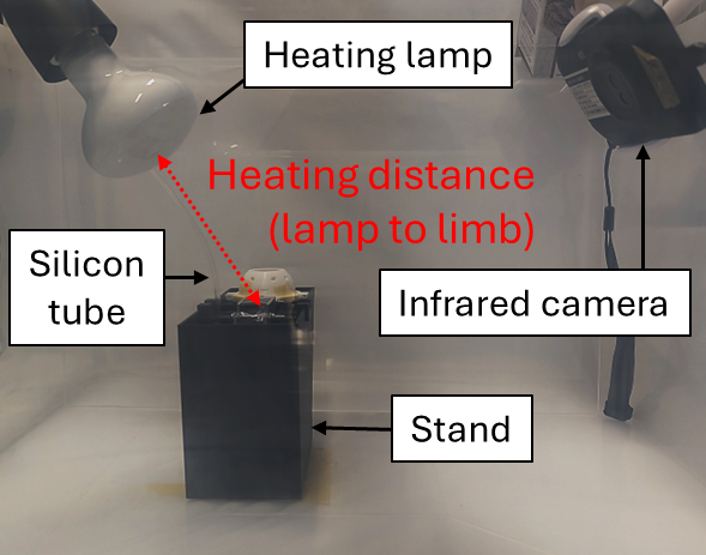}
      \label{Setup}
   }
   \subfloat[]{
      \includegraphics[width=0.21\textwidth]{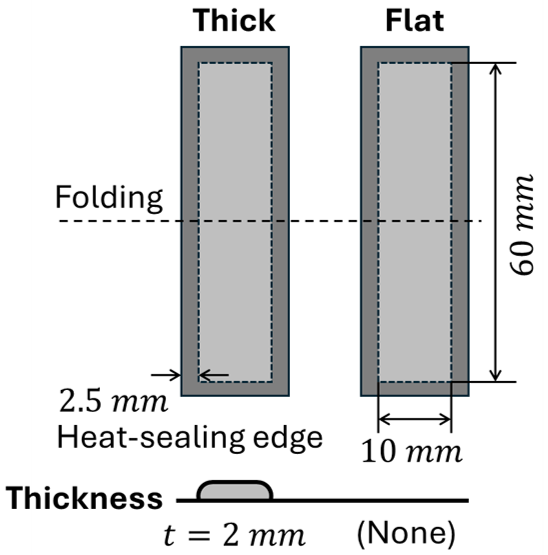}
      \label{Design}
   }
   \caption{The experimental setup and different pouch designs. (a) The setup included a heating lamp and an infrared camera. A tube was connected to supply water in the submerged conditions. (b) The dimensions of the pouch actuators with the thick (left) and the flat design (right). The dark grey area indicated the area where heat-sealing was applied.}
   \label{experimental}
\end{figure}

Two actuator geometries were fabricated to investigate the effect of internal expansion volume on actuation performance. As illustrated in Fig. \ref{Design}, both designs share the same overall outline with a heat-sealing edge of 2.5 mm. The thick actuator includes an internal spacer with a thickness of 2 mm to maintain the internal cavity during fabrication and provide additional expansion space for the working fluid. In contrast, the flat actuator has no internal spacer, resulting in a thinner pouch structure. The soft actuators were folded along the dotted line shown in Fig.~\ref{Design}, enabling directional bending along a single axis in a low stiffness state.

This folding-joint concept is inspired by folding actuators used in origami-inspired soft robots \cite{Sun, Li2, Medina}. Such designs efficiently translate localized actuation into angular motion while improving controllability and stiffness modulation in soft structures.

\subsection{Submerged Conditions}

To investigate the influence of buoyancy on limb actuation, additional experiments were conducted with the robot operating in water. Unlike the dry condition described in the previous section, where heating was provided only through radiative excitation from the heating lamp, the submerged experiments involved both buoyancy interaction and heat transfer through the surrounding fluid.

The limb was partially submerged while maintaining the same mechanical configuration as in the radiative heating experiments. A silicone tube connected to the chamber inside the stand enabled controlled adjustment of the water level during the tests. Changes in water level indicated by the chamber scale were used as an indicator of buoyant lift acting on the limb.

Both ambient-temperature water and heated water conditions were examined. For the warm-water experiments, preheated water at approximately 55 °C was prepared using an electric water kettle (SEKAER, SY-618A) and delivered into the container through a 50 mL syringe (TERUMO, SS-50ESZ) connected to the tube. In this condition, the actuator was heated through convective heat transfer from the surrounding water.

\section{Result and Discussion}

\subsection{Temperature Response under Different Heating Methods}

The thermal response of the actuator was first evaluated using a single pouch actuator to determine the temperature required to initiate phase-change actuation. This simplified configuration allowed the heating characteristics to be measured without the mechanical influence of the limb structure. Table \ref{Tab1} summarizes the heating sources, input power, heating time required to raise the actuator temperature from 25 °C to 40 °C, which corresponds to the onset of the phase-change process, and the estimated input energy for each method.

Under radiative heating, the 100 W basking lamp provided a stable heating. When positioned 10 cm above the actuator, the lamp raised the maximum temperature to 63.9 °C, exceeding the activation threshold of 57.3 °C and producing full actuator expansion. Increasing the lamp distance to 15 cm reduced the maximum temperature to 61.2 °C, resulting in partial actuation due to the lower heating intensity and uneven temperature distribution. The corresponding input energy required to reach 40 °C was estimated to be 3.5 kJ and 8.1 kJ, respectively.

\begin{table}[tbhp]
   \caption{Temperature Response for Each Method}
   \begin{center}
   \begin{tabular}{|c|l|c|c|c|c|}
   \hline
    \multirow{3}{*}{Medium}  & \multirow{2}{*}{Heating} & \multirow{2}{*}{Power} & {Heating} & Input & Maximum \\
           & \multirow{2}{*}{source}  &  \multirow{2}{*}{(W)}  &  {time (s)} & energy  & temp.\\
           &  &  & (40°C) & (kJ)  & ($^\circ$C)\\
   \hline
   \multirow{2}{*}{Air} & Lamp (10 cm) &  \multirow{2}{*}{100}  & 35 & $3.5$ & 63.9 \\
   \cline{2-2}   \cline{4-6}
     & Lamp (15 cm) &  & 81 & $8.1$ & 61.2\\
   \hline
    {Water}   & Lamp (10 cm) & 100 & \multicolumn{3}{c|}{Not reach 40°C} \\
   \cline{2-6}
    {(100 ml)}  & Kettle & 300 & {48} & {$14.4$} & {100}\\
   \hline
   \end{tabular}
   \end{center}
   \label{Tab1}
\end{table}

A halogen illumination source was also tested as an alternative heating method, but the localized heating was insufficient to uniformly heat the actuator for phase-change activation.

In submerged conditions, radiative heating from the lamp was insufficient to activate the actuator. Although the exposed portion of the submerged actuator reached 47.8 °C, the surrounding water absorbed part of the heat, reaching approximately 39.6 °C and preventing the submerged portion of the working fluid from reaching the phase-change temperature. As a result, no actuation occurred under this condition.

To overcome this limitation, convective heating using preheated water was introduced. Water heated to 55 °C in 48 s using a kettle was supplied instead, allowing the surrounding fluid to transfer heat to the actuator through convection and raise the working fluid above 40 °C. The estimated input energy required for this heating method was 14.4 kJ.

These results demonstrate that radiative heating is effective for actuator activation in air, whereas submerged environments require convective heating due to the higher thermal mass and heat capacity of water.

\subsection{Actuation Behavior of the Pouch Actuator and Limb}

The intrinsic thermal and mechanical responses of the thick and flat pouch actuators were first characterized independently to compare the influence of actuator geometry during phase change. The thick and flat pouches contained approximately 0.4 mL and 0.2 mL of HFE-71DE, respectively, creating two internal volume conditions. Both geometries exhibited repeatable actuation cycles during heating and cooling, while vapor expansion was constrained by the pouch volume.

\begin{figure}[thpb]
   \centering
   \subfloat[]{
      \includegraphics[width=0.23\textwidth]{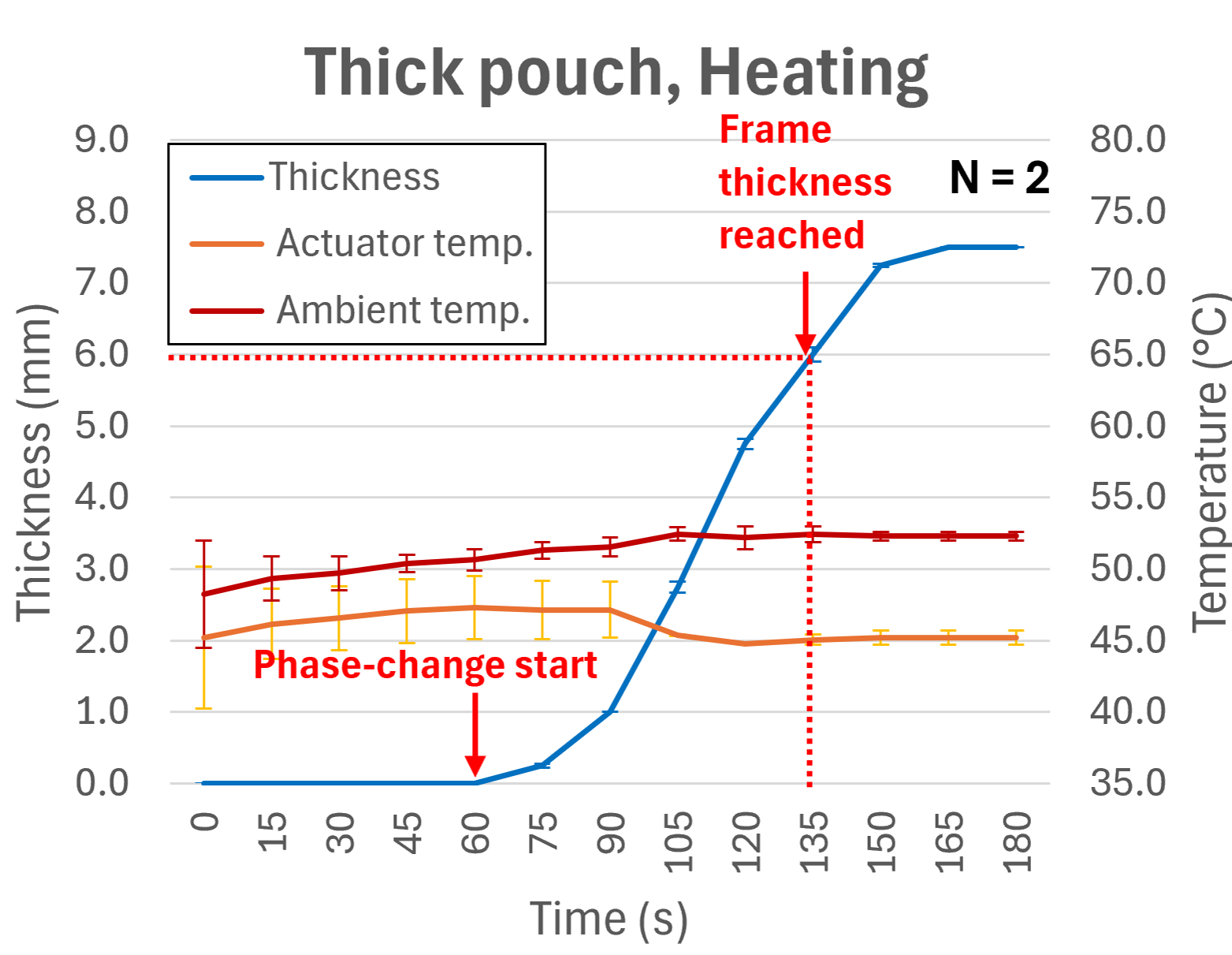}
      \label{Act_Thick_Heating}
   }
   \subfloat[]{
      \includegraphics[width=0.23\textwidth]{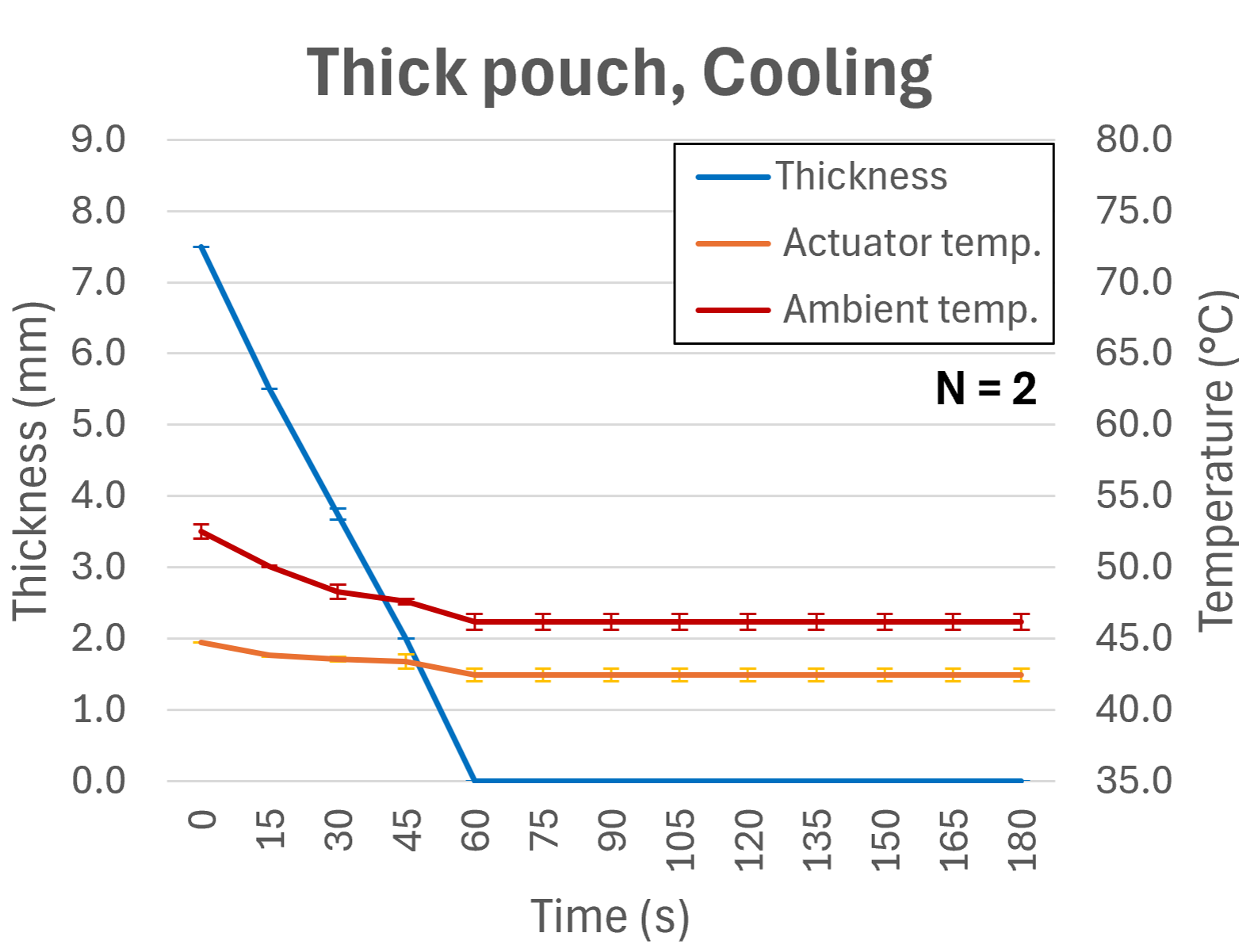}
      \label{Act_Thick_Cooling}
   }\hfill
   \subfloat[]{
      \includegraphics[width=0.23\textwidth]{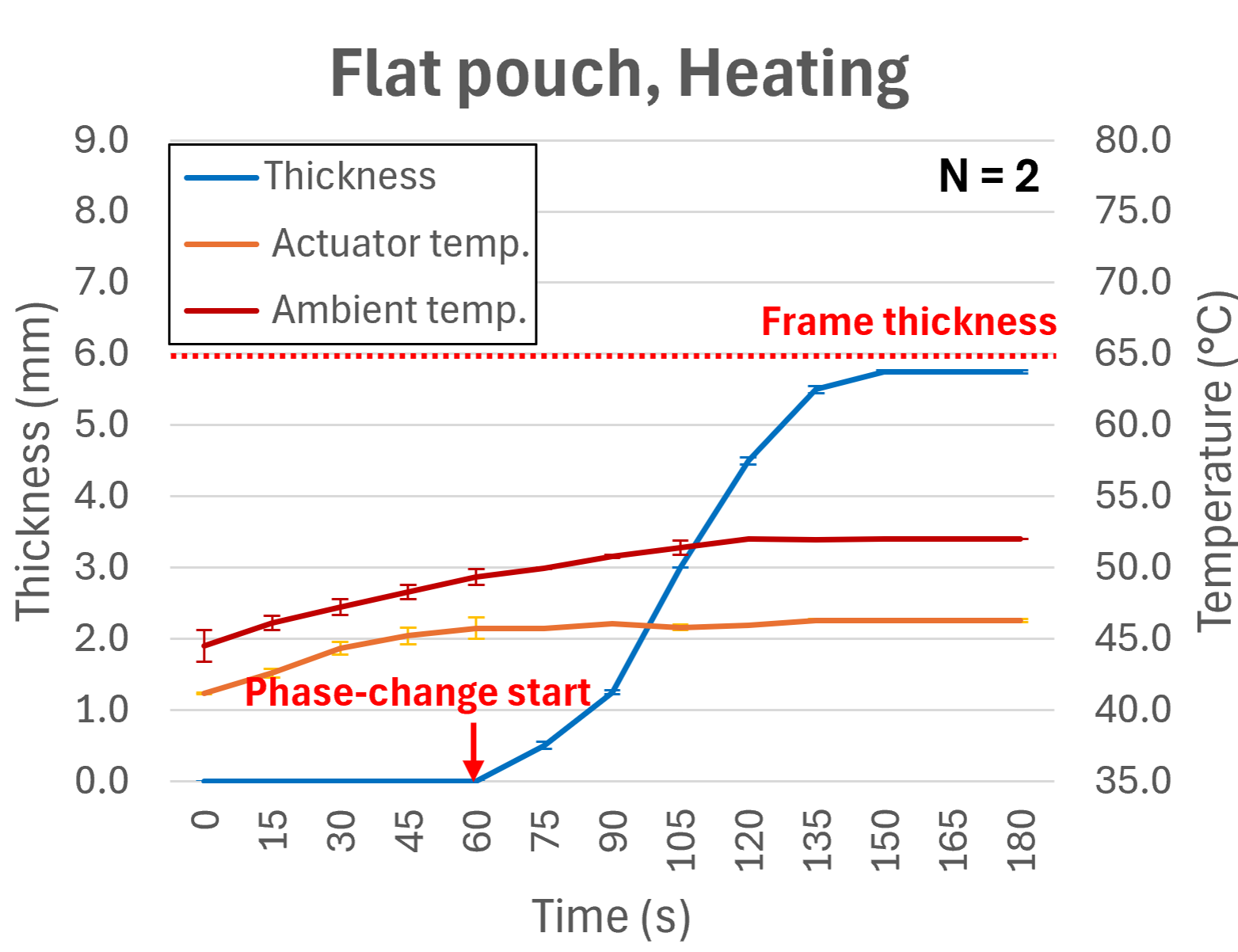}
      \label{Act_Flat_Heating}
   }
   \subfloat[]{
      \includegraphics[width=0.23\textwidth]{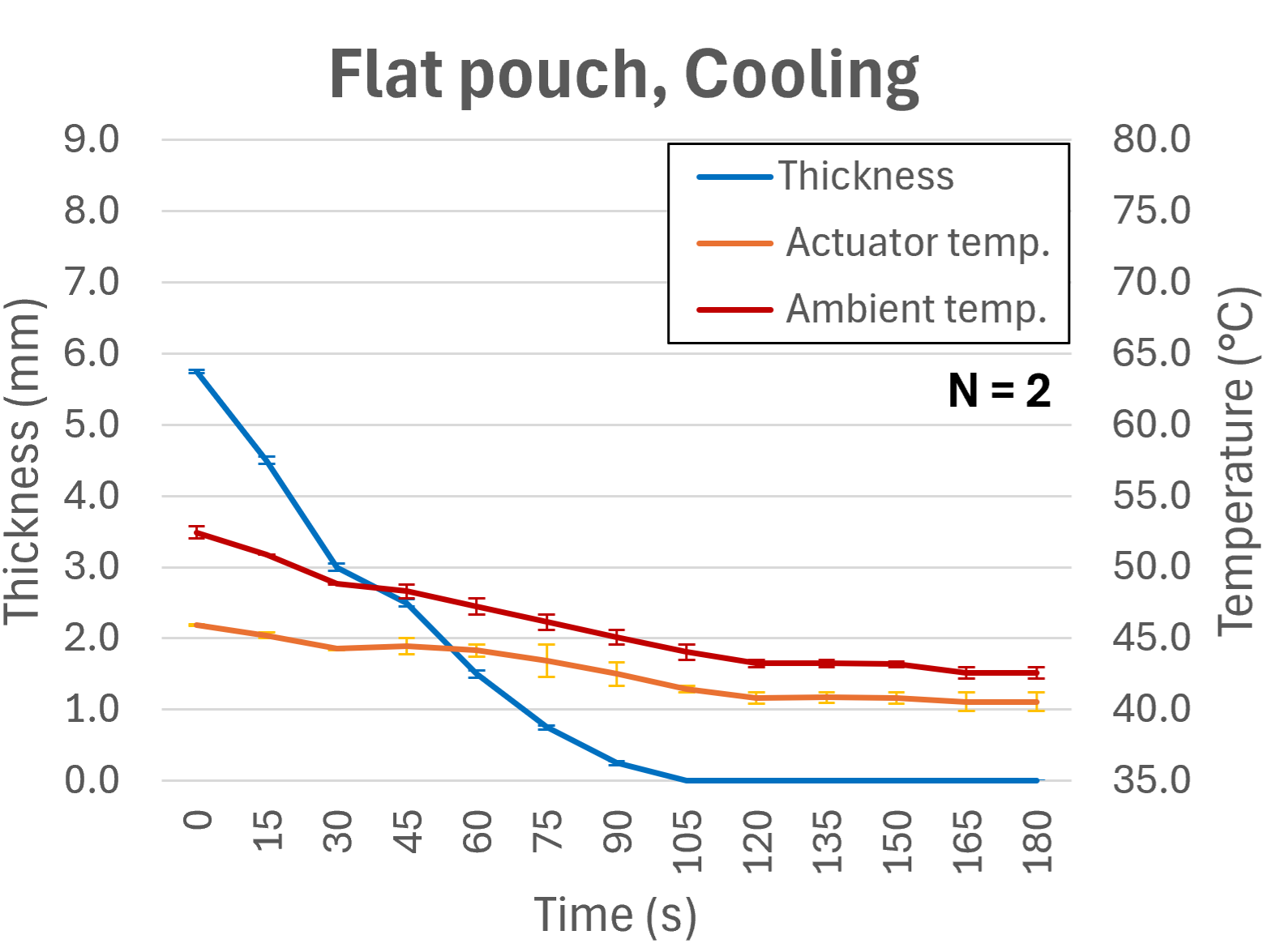}
      \label{Act_Flat_Cooling}
   }
   
   \caption{The results of phase-change actuators' expansion during (a), (b) heating and cooling of the thick actuator, (c), (d) heating and cooling of the flat actuator. Lines indicate mean values with standard deviation ($N = 2$). }
   \label{Actu}
\end{figure}

During heating (Fig.~\ref{Act_Thick_Heating}, \ref{Act_Flat_Heating}), both actuators exhibited repeatable expansion as the actuator temperature approached the phase-change region. The onset of expansion occurred near 45 °C, corresponding to the liquid-vapor transition of the working fluid. The thick pouch showed a larger volumetric deformation, reaching a maximum thickness of approximately 8.5 mm, whereas the flat pouch expanded to about 5.8 mm. This difference arises from the larger internal vapor volume of the thick design, which allows greater pressure-driven expansion. The preheating process took about 2-5 minutes to preheat the surrounding space to raise the actuator temperature to slightly below the phase-change region (38 °C), after which rapid deformation occurred, causing the pouch to reach the maximum expansion.  

During cooling (Fig.~\ref{Act_Thick_Cooling}, \ref{Act_Flat_Cooling}), both actuators gradually returned to their original thickness as vapor condensed back into liquid. The thick actuator exhibited a steeper deformation curve and faster recovery within 60 seconds, indicating stronger pressure buildup and faster condensation dynamics. In contrast, the flat actuator retained residual heat longer, resulting in a slower recovery process extending to roughly 100 seconds. Both designs were mechanically stable after three repeated activations without leakage or delamination.

Both actuator geometries were then integrated into the single-joint exoskeletal limb to evaluate bending performance and force transmission. The actuator was mounted near the hinge between the upper and lower limb segments, allowing pouch expansion to produce rotational motion of the limb.

\begin{figure}[thpb]
   \centering
   \subfloat[]{
      \includegraphics[width=0.23\textwidth]{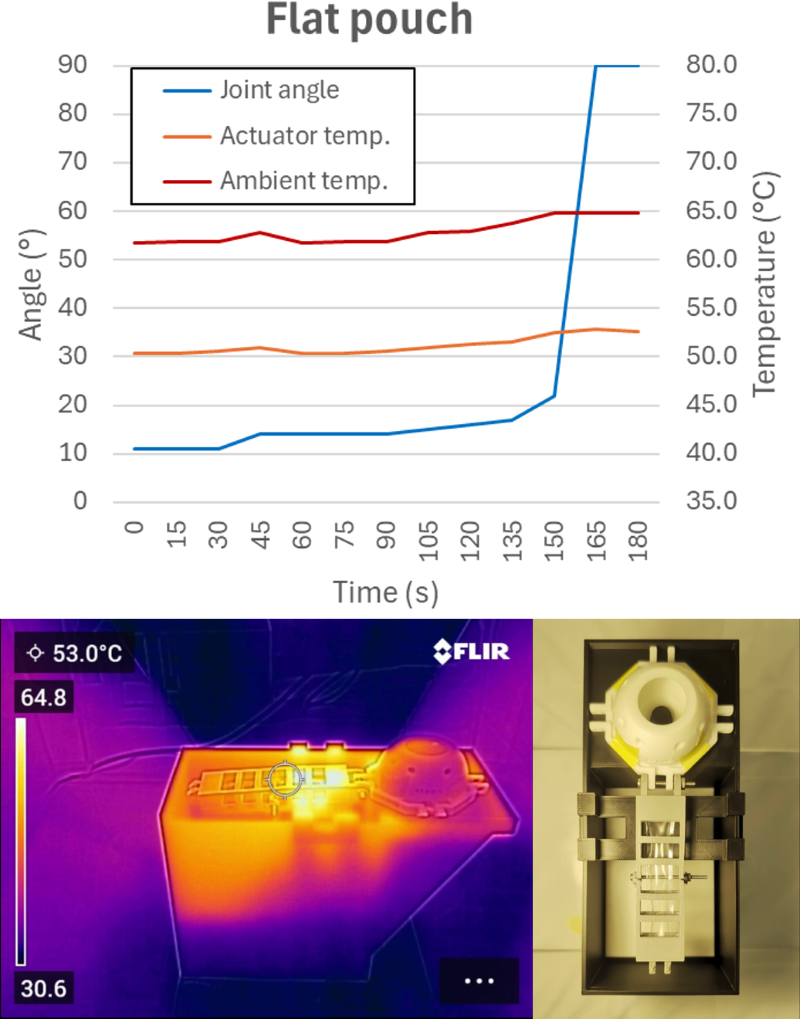}
      \label{Exo1}
   }
   \subfloat[]{
      \includegraphics[width=0.23\textwidth]{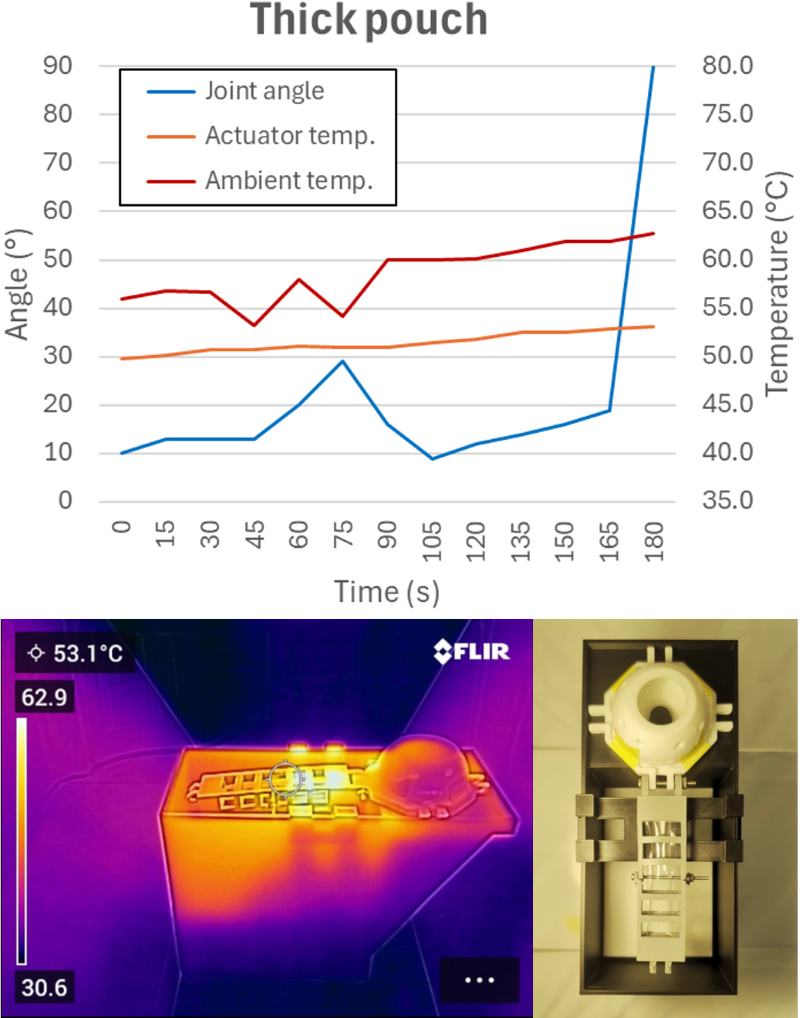}
      \label{Exo2}
   }
   \caption{The comparison of the exoskeletal limb's joint angle in different conditions. The actuation of the limb using (a) a flat pouch, (b) a thick pouch.}
   \label{ExoAll1}
\end{figure}

Under radiative heating from the basking lamp, both actuators generated smooth and repeatable bending of the limb (Fig.~\ref{Exo1},\ref{Exo2}). As the actuator temperature increased, vapor pressure within the pouch produced expansion forces that rotated the lower limb segment. The joint angle increased gradually until reaching approximately 90°, after which the limb remained stable. The thick actuator produced slightly larger deformation due to its greater internal volume, while the flat actuator responded more quickly because of its smaller thermal mass. 
To evaluate the energy required for limb actuation, the electrical input energy was estimated from the heating power and duration (Table~\ref{Tab2}). The input energy was calculated using,

$$E=Pt$$

\begin{table}[thpb]
   \caption{Energy Comparison for Each Geometry Design}
   \begin{center}
   \begin{tabular}{|c|l|c|c|c|c|}
   \hline
      \multirow{2}{*}{Pouch}         & \multirow{2}{*}{Heating} & Time   & \multirow{2}{*}{Acquired}           & Energy     & \multirow{2}{*}{Efficiency}\\
      \multirow{2}{*}{geometry}  & \multirow{2}{*}{source}    & used   & \multirow{2}{*}{angle ($^\circ$)}   & consum-   & \multirow{2}{*}{(°/kJ)}\\
       &           & (s)    &                    & ption (kJ)    & \\
   \hline
      Flat & Lamp & 470 & 90 & $\sim 47$ & 1.91\\
   \hline
      Thick & Lamp & 480 & 90 & $\sim 48$ & 1.875\\
   \hline
   \end{tabular}
   \end{center}
   \label{Tab2}
\end{table}

where $P$ is the power of the device and $t$ is the heating time required to reach full limb rotation. Both actuator geometries achieved similar maximum bending angles of approximately 90°. The flat actuator required approximately 47 kJ, while the thick actuator required approximately 48 kJ of input energy under identical heating conditions. The efficiency was estimated as the ratio between the achieved joint angle and the total input energy, as 
$$\mu=\theta /E $$

The flat actuator showed a slightly higher efficiency of 1.91 °/kJ, compared with 1.88 °/kJ for the thick actuator. 

This result suggests that the thick actuator provides larger volumetric expansion (8.5 mm versus 5.8 mm thickness), while the flat geometry converts thermal energy into mechanical motion more efficiently due to its lower thermal mass.

\subsection{Buoyancy-Assisted Motion in Submerged Conditions}

In Fig.~\ref{Act_Thick_Heating} and Fig.~\ref{Act_Flat_Heating}, the red dotted line indicates the inner frame space. The thick actuator expanded to fill this space more effectively and fully actuated the limb, whereas the flat actuator only partially filled the region. Therefore, the thick configuration was selected for this experiment. The limb was placed in the stand chamber and partially submerged to evaluate the interaction between thermal actuation and buoyancy under two water conditions: normal water (25 °C) and warm water (55 °C).

\begin{figure}[thpb]
   \centering
      \subfloat[]{
      \includegraphics[width=0.23\textwidth]{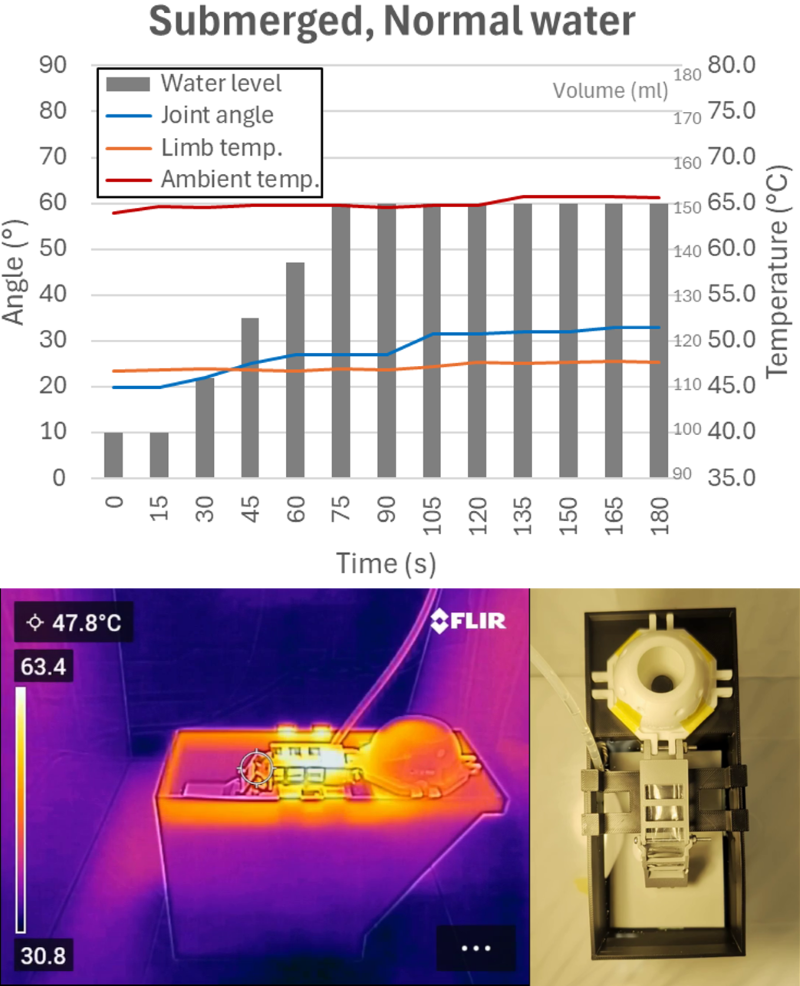}
      \label{Exo3}
   }
   \subfloat[]{
      \includegraphics[width=0.23\textwidth]{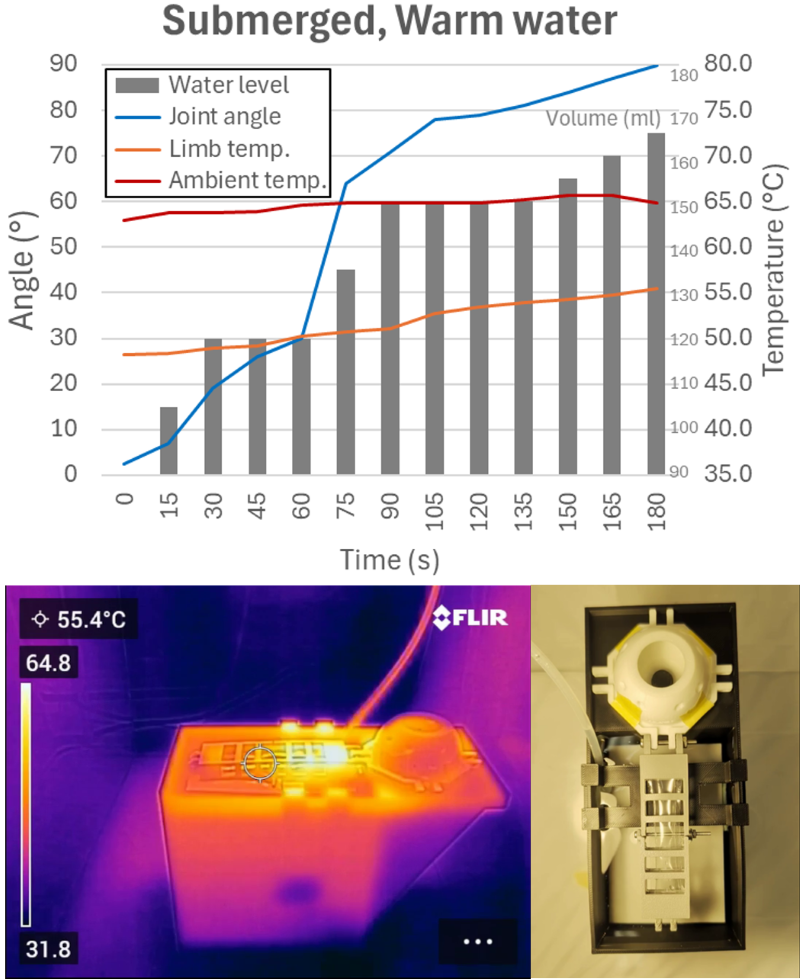}
      \label{Exo4}
   }
   \caption{The comparison of the exoskeletal limb's joint angle in different conditions. (a) submerged/normal water, (b) submerged/warm water.}
   \label{ExoAll2}
\end{figure}

Under normal water conditions (Fig.~\ref{Exo3}), buoyancy partially reduced the gravitational load acting on the hinge and produced a small initial upward displacement of the limb. However, the surrounding water acted as a thermal sink that prevented the working fluid from reaching the phase-change threshold. As a result, the system showed limited actuation even after 150 mL of water input, reaching a maximum bending angle of approximately 33° despite extended heating.

\begin{table}[thpb]
   \caption{Energy Comparison for Each Condition}
   \begin{center}
   \begin{tabular}{|c|c|l|c|c|c|c|}
   \hline
           &         & \multirow{2}{*}{Heating} & Time   & \multirow{2}{*}{Acquired}           & Energy     & \multirow{2}{*}{Efficiency}\\
           & Medium  & \multirow{2}{*}{source}    & used   & \multirow{2}{*}{angle ($^\circ$)}   & consum-   &  \multirow{2}{*}{(°/kJ)}\\
           &         &           & (s)    &                    & ption (kJ)    & \\
   \hline
     1 & Air & Lamp & \multirow{2}{*}{600} & \multirow{2}{*}{33} & $60$ & \multirow{2}{*}{0.55}\\
   \cline{2-3} \cline{6-6}
      & Water & None & &  & 0 & \\
   \hline
     2 & Air & Lamp & 345 & \multirow{2}{*}{90} & $34.5$ & \multirow{2}{*}{1.84}\\
   \cline{2-4} \cline{6-6}
      & Water & Kettle & 48 &  & $14.4$ & \\
   \hline
   \end{tabular}
   \end{center}
   \label{Tab3}
\end{table}

Under warm water conditions (Fig.~\ref{Exo4}), the surrounding liquid provided additional conductive heating, allowing the working fluid to reach the phase-change temperature more rapidly, while buoyancy partially reduced the gravitational load acting on the hinge. Since buoyant force increases with submerged volume, the amount of water introduced into the chamber was used as an approximate indicator of buoyancy-assisted lift. Significant limb bending occurred after approximately 120 mL of warm water input, suggesting that buoyancy alone was insufficient without convective heating-induced vapor expansion.

The earlier lifting of the limb reduced the mechanical resistance of the fold region, allowing the vaporized working fluid to pass more easily through the folded pouch structure. As vapor pressure increased, the actuator expanded more effectively across the joint, resulting in rapid bending of the limb. The combined effect of convective heating and buoyancy assistance enabled the limb to approach 90° rotation within a shorter time period compared with the dry condition (Fig.~\ref{Exo2}), where the joint angle dropped sharply at around 75 s, suggesting that the partial expansion alone could not maintain stable bending under gravitational load.

The energy consumption for both conditions is summarized in Table~\ref{Tab3}. Under normal water conditions, approximately 60 kJ of input energy was supplied through radiative heating over an extended period of 600 s, yet the actuator produced only limited motion with an efficiency of 0.55 °/kJ. In contrast, warm water operation enabled approximately 90° bending within 345 s using 48.9 kJ, corresponding to an efficiency of 1.84 °/kJ.

These results demonstrate that the surrounding fluid environment significantly influences actuator performance. Cold water provides buoyant support but suppresses phase change through heat dissipation, whereas warm water enhances actuator expansion through combined convective heating and buoyancy assistance.

\subsection{Discussion}

This study focuses on investigating the fundamental interaction between phase-change actuation, buoyancy, and environmental heat transfer in hybrid air-water conditions, with the purpose of evaluating the feasibility and actuation behavior of the mechanism. The basking lamp provided stable actuation in air, allowing the actuator to reach the phase-change region and produce repeatable bending motion. However, radiative heating alone was insufficient to warm the surrounding water due to its high thermal mass and heat capacity.

The comparison between the thick and flat designs suggests that pouch geometry and working-fluid volume influence actuation behavior. The thick pouch contained twice the fluid volume of the flat pouch, providing greater vapor expansion and mechanical output but requiring higher thermal load for heating. In contrast, the flat pouch allowed faster thermal response but limited expansion volume. Future work will independently investigate geometry and fluid volume to further isolate their influence on actuation performance.

Submerged experiments indicated that environmental heat sources and buoyancy can enhance the efficiency of thermally driven soft actuators. In cold water, the surrounding fluid acted as a thermal sink that prevented phase change, resulting in limited motion despite buoyant lift. In contrast, warm water provided both buoyant support and convective heating, allowing earlier lifting of the limb and facilitating vapor expansion across the folded actuator structure.

After heating is removed, the actuator relaxes through vapor condensation and passive recovery of the folded pouch structure. Therefore, the current mechanism is more suitable for slow creeping actuation, environmentally responsive motion, or systems operating under gradual temperature fluctuations, rather than high-frequency cyclic locomotion.

These findings suggest potential applications in amphibious robots, underwater rehabilitation and assistive devices, floating environmental sensing platforms, and thermally responsive aquatic mechanisms. By utilizing environmental heat and buoyancy to assist motion, the actuator could support passive or energy-efficient actuation with reduced onboard power requirements. Furthermore, the boiling temperature of the working fluid can be selected according to the desired activation temperature range.

\section{Conclusion}

This study investigated a phase-change pouch actuator integrated into a lightweight exoskeletal limb operating in air and hybrid air-water environments. Experimental results showed that actuator geometry influenced deformation and thermal response, while warm-water submerged conditions improved actuation through combined convective heating and buoyancy assistance. These results demonstrate the potential of environmentally assisted phase-change actuation for energy-efficient soft robotic systems. Future work will focus on improving thermal efficiency, embedded heating elements, and control strategies for practical robotic applications.

\addtolength{\textheight}{-12cm}   




\section*{Acknowledgment}

This study was partially supported by JST [Moonshot R\&D][Grant Number JPMJMS2034] and MEXT/JSPS KAKENHI Grant Number JP23H04343.


\end{document}